\documentclass[10pt]{article}

\usepackage[section]{placeins}   
\usepackage{fvextra} 
\usepackage{float}
\usepackage{amsmath} 
\usepackage{amssymb}
\usepackage{url}
\usepackage{csagh}
\usepackage{graphicx}

\DefineVerbatimEnvironment{prompt}{Verbatim}{
  breaklines=true,
  breakanywhere=true,
  fontsize=\scriptsize,
  baselinestretch=1,
  xleftmargin=0em,
  xrightmargin=0em
}

\newcommand{\tighttab}{%
  \scriptsize
  \setlength{\tabcolsep}{3pt}%
  \renewcommand{\arraystretch}{1.0}%
}

\begin{document}
\begin{opening}

\title{Criterion-Level LLM Judging Improves Human Alignment in Enterprise Evaluation}

\begin{abstract}
For enterprises to adopt LLMs, repeatable and explainable evaluation is critical. We study \textbf{LLM-as-a-judge} evaluation \textbf{with binary criteria}, and compare four mechanisms by which a judge can score the same checklist: \textbf{Aggregated-Score}, \textbf{Aggregated-Count}, \textbf{Batched} and \textbf{Per-Criterion}. All four are run against the same frozen answers on an anonymized proprietary dataset from [ANONYMISED-COMPANY]'s production quality gate (63 question--answer pairs, 182 Subject Matter Expert (SME)-authored criteria), with 100 runs per mechanism and two judges from different providers, Gemini and Sonnet.

Deciding each criterion in its own call ranks first on every question-level measure for both judges. The criterion-level effect of Per-Criterion judging is $\Delta\mu = +0.027$ for Gemini and $+0.010$ for Sonnet. No pairwise comparison between judging mechanisms reaches significance on either judge; the Friedman tests give $\chi^2(3)=1.28$, $p=0.73$ for Gemini and $\chi^2(3)=4.37$, $p=0.22$ for Sonnet.

The comparison also yields three additional findings. Errors are extremely concentrated: only $12$--$16$ of $182$ criteria are ever judged incorrectly, which bounds what any comparison on such a benchmark can resolve and suggests how one should be built to discriminate between mechanisms. Both judges are systematically \emph{lenient}, with false positives exceeding false negatives by an order of magnitude, so a judge used as a quality gate errs toward passing answers a human would reject. Run-to-run instability under a semantically irrelevant prompt perturbation differs by judge: one question in eight moved between runs for Gemini, while $90.5$--$98.4\%$ of Sonnet questions were stable across mechanisms. We release the run artifacts for both judges and the analysis pipeline that generates every table in this paper. The paper has been accepted for publication in Computer Science journal: http://journals.agh.edu.pl/csci
\end{abstract}



\author[Department of Computer Science, AGH University of Krakow, Poland, adam.niedzialkowski@agh.edu.pl]{Adam Niedzia{\l}kowski, Patryk Skalski, Bartosz Zi{\'o}{\l}ko}
\author[Ocado Polska]{Konrad Wadas, Damian Jag{\l}owski, Jakub Zawadzki, Jan Nowak}
\author[GPC]{Mariusz Mikoszek}
\author[Independent Researcher]{Micha{\l} Stadryniak, Amadeusz Hercog}

\end{opening}

\section{Introduction}
\label{sec:introduction}

Enterprise adoption of Large Language Models continues to grow \cite{openai2025enterpriseai}, and knowledge management --- systems that answer an employee's question from internal company documentation --- is among the most common early applications \cite{singla2025stateofai}. Because such systems answer in free text, an organisation deploying one needs a way to decide, repeatedly and defensibly, whether a given answer is good enough to ship. Public benchmarks do not settle this: they measure general model capability, which does not transfer to a particular company's corpus and conventions, so internal system-specific benchmarks are needed instead \cite{Zhang2025EnterpriseBenchmarks}.

A practical way to build one is to have Subject Matter Experts (SMEs) write explicit binary criteria for each question --- concrete, checkable requirements on an acceptable answer --- and then have an LLM judge decide which are satisfied \cite{zheng2023judging}. Frameworks such as CheckEval provide the scaffolding for this \cite{lee2025checkeval}. The appeal for an enterprise is that the criteria are auditable: an SME can read them, dispute them, and trace a failing score to the specific requirement that was missed.

This leaves open a question that has received little attention. Given the same question, the same answer and the same criteria, there is more than one way to ask a judge for its verdicts: as a single score, as a count, as a list of booleans in one call, or one criterion at a time. These formats demand different amounts of implicit aggregation from the judge, and there is reason to expect the choice to matter, since judges are known to be sensitive to how a task is posed \cite{murugadoss2025evaluating,chen2025saferorluckier}. Which format should a practitioner choose, and how much does it actually change the result?

We answer this by holding everything else fixed. Four scoring mechanisms are compared on the same frozen answers against the same SME criteria, with prompts that differ only in the required output schema: (i) an aggregated scalar score, (ii) an aggregated count, (iii) batched criterion-level decisions in one call, and (iv) one call per criterion. Each is run 100 times, with a semantically irrelevant identifier prefixed to the prompt so that run-to-run variation can be measured. The entire design is then repeated with Sonnet, a judge from a different provider, which reveals which observed patterns are consistent across the two judges and which differ between them.

\paragraph{Contributions}
\begin{enumerate}
  \item A controlled comparison of four answer formats for binary-criteria judging, isolating the format from the confounds --- criteria generation, prompt wording, judge model --- that differ between the frameworks these formats normally come embedded in.
  \item A replication with Gemini and Sonnet, judges from different providers, in which Per-Criterion gives the best question-level scores for both, its criterion-level effect is $+0.027$ for Gemini and $+0.010$ for Sonnet, and observed run-to-run stability differs.
  \item An account of why a benchmark of this size cannot resolve the differences involved: errors concentrate in a small minority of criteria, which bounds the effective sample for any comparison between mechanisms and has direct implications for how such a benchmark should be assembled.
  \item Evidence that both judges are systematically lenient, failing in the direction that passes answers an expert would reject --- a property no choice of mechanism corrected.
  \item A released artifact: the run outputs for both judges and the analysis pipeline that generates every table in this paper.
\end{enumerate}
In addition, we provide a practical taxonomy of criterion forms for closed-domain benchmarks.

\subsection*{Research Questions}

\textbf{RQ1:} How does the evaluation mechanism affect agreement with the human evaluator, and in particular does deciding each criterion separately improve agreement over aggregated scoring?

\textbf{RQ2:} How does the evaluation mechanism affect the stability of LLM-as-a-judge evaluation, and how does observed stability differ between Gemini and Sonnet?

\textbf{RQ3:} How does the evaluation mechanism affect the cost and latency of the evaluation?

\section{Related work}
\label{sec:related}

\subsection{Evaluating free-text answers}

Evaluating free-text output against a reference is a long-standing difficulty: an answer can be correct in many surface forms, and string-overlap measures penalise paraphrase. Two responses to this have converged in recent work. One decomposes correctness into verifiable propositions and checks each against a source, as in attributed question answering, where a claim is judged by whether the cited evidence supports it \cite{bohnet2023attributedqa}. The other replaces the human rater with a model, asking a second LLM to score the output directly \cite{zheng2023judging}. Surveys of the area describe both as established practice while noting that no single protocol has become standard \cite{Chang2024SurveyLLMEval}, and evaluation methodology of this kind now forms part of how frontier models are reported \cite{openai2024gpt4report}.

Our setting inherits the first idea and uses the second as its instrument. The criteria are verifiable propositions about an answer, authored in advance by domain experts rather than extracted from it, and the judge is an LLM with no access to a retrieval corpus.

\subsection{How a judge is asked to score}
\label{sec:related-scoring}

Existing LLM-as-a-judge work uses three broad answer formats, and the choice among them is what our study varies.

\paragraph{Continuous scalar.} The judge reads the output and returns a single number. G-Eval is the canonical instance: the judge is given the task definition and evaluation criteria, produces chain-of-thought reasoning, and emits a scalar quality score \cite{liu-et-al:geval}. The approach correlates well with human judgement on open-ended generation tasks, but the resulting score is opaque --- it cannot be attributed to any particular requirement --- and the judge must perform an implicit weighting of heterogeneous considerations before answering.

\paragraph{Pairwise comparison.} The judge is shown two candidate outputs and states which is better; individual judgements are then aggregated into a ranking, as in the arena-style evaluations that accompany MT-Bench \cite{zheng2023judging}. Pairwise judgements are easier for both humans and models to make reliably than absolute ones, which is why the format is dominant for ranking systems against one another.

\paragraph{Checklist.} The judge is given an explicit list of binary requirements and reports which are satisfied. CheckEval builds an evaluation framework on exactly this principle, decomposing an evaluation dimension into binary checklist questions on the grounds that a binary decision is more reliable and more interpretable than a graded one \cite{lee2025checkeval}.

\paragraph{Why this work uses binary criteria.} We assess whether a model-generated answer meets the SME-authored criteria for that question. This is an absolute assessment of one answer against the requirements, rather than a preference between two answers. The [ANONYMISED-COMPANY] SMEs built the quality gate by decomposing answer assessment into binary sub-criteria; the aggregated score is the metric used to monitor system quality over time. This checklist construction gives each requirement a verdict that an SME can author, audit and dispute, as in CheckEval's binary checklist framework \cite{lee2025checkeval}. We compare output formats, mechanisms and judges only to select the most suitable evaluation method for this assessment. Pairwise comparison answers a different question: which of two answers is better, rather than whether one answer meets the requirements. We therefore study how the judge should produce the checklist verdicts.

\subsection{Reliability of LLM judges}
\label{sec:related-reliability}

A body of work establishes that LLM judges are less stable than their apparent precision suggests. Judges do not fully adhere to the evaluation instructions they are given \cite{murugadoss2025evaluating}; safety evaluators can be swayed by artifacts of presentation that carry no bearing on safety \cite{chen2025saferorluckier}; model outputs shift under perturbations that preserve meaning \cite{alahmari2026llmrobustness}, and repeated evaluation of the same input does not always return the same answer \cite{ouyang2024stabilitychatgpt_electronics}. Related work on consistency shows that a model solving harder instances of a task does not guarantee it solves easier ones \cite{yang2024consiseval}, which cautions against inferring judge reliability on a subgroup from its aggregate performance.

Reliability studies also use calibration tied to their scoring scheme. In pairwise evaluation, swapping response order and averaging the two judgments mitigates position bias \cite{zheng2023judging}; that procedure does not apply to our absolute, criterion-level verdicts, and we do not calibrate them against SME labels.

In expert domains specifically, LLM judgements have been found to diverge from those of domain specialists in ways that generic evaluation does not reveal \cite{szymanski-et-al:iui-llm-judge-limitations}. This is the closest prior work to our setting, and our results are consistent with it: both judges we study are systematically lenient relative to the SME, and the divergence is concentrated in the criteria requiring domain interpretation rather than mechanical checking.

Our contribution to this line is to hold the judge, the answers and the criteria fixed while varying only the answer \emph{format} demanded of the judge, and to measure stability under a perturbation --- a semantically empty run identifier --- chosen so that any variation it produces cannot be attributed to a change in the task. Gemini and Sonnet show different observed run-to-run stability (Section~\ref{sec:second-judge}).

\subsection{Domain-specific and enterprise benchmarks}
\label{sec:related-benchmarks}

Public benchmarks measure general capability and are not designed to predict behaviour on a particular company's corpus; the case for enterprise-specific benchmarks, and the difficulty of constructing them, is set out by Zhang et al. \cite{Zhang2025EnterpriseBenchmarks}. The same argument appears in the RAG literature as a shift from model-centric benchmarks toward system-level metrics, on the grounds that what a deployment needs to know is how the assembled system behaves, not how its generator ranks in isolation \cite{dewaal-et-al:rag-evaluation-system-level}. Our benchmark is system-level in exactly this sense: the answers under evaluation were produced by a deployed retrieval-augmented system, and the criteria encode what the organisation requires of an answer.

Benchmarks of this kind are typically small, because their items must be authored by domain experts. A scoping review of evaluation in the medical field found that most test-based evaluations used at most 100 questions and most expert-evaluation studies at most 50 queries \cite{lee-et-al:medical-llm-eval-scoping}. Our 63 questions and 182 criteria sit within that range. Section~\ref{sec:limitations} treats the consequences for statistical resolution, which we regard as the central limitation of studies at this scale --- our own included.

\subsection{Positioning of this work}
\label{sec:related-positioning}

All four mechanisms are based on existing evaluation formats. Aggregated-Score applies G-Eval's continuous-scalar format to a checklist \cite{liu-et-al:geval}. Aggregated-Count is a variant of that format which expresses the score as a count rather than a fraction. Batched uses CheckEval's checklist format, in which all criteria for an item are judged in one call \cite{lee2025checkeval}. Per-Criterion is a variant of the checklist format that evaluates one criterion per call.

What is new is the controlled comparison. These formats are normally embedded in whole frameworks that also differ in how criteria are generated, how prompts are written, and which model is used, so a comparison of the frameworks cannot isolate the effect of the answer format. We hold all of that constant --- the same frozen answers, the same SME-authored criteria, the same minimal prompt differing only in the required output schema, the same judge --- and vary only the format. We then repeat the entire design with Sonnet, a judge from a different provider. This design isolates the effect of the answer format from framework-level differences.

The summary of what that comparison yields is given in Section~\ref{sec:conclusions}: Per-Criterion gives the best question-level scores for both judges, but the observed differences are smaller than a benchmark of this size can resolve, and its criterion-level effect is $+0.027$ for Gemini and $+0.010$ for Sonnet. The comparison also shows that errors concentrate in a handful of criteria, both judges are lenient, and observed stability differs between Gemini and Sonnet.

\section{Problem setup}
\label{sec:problem-setup}
We evaluate the quality of LLM-generated free-text answers to enterprise knowledge questions using an LLM-as-a-judge framework. Each evaluation instance consists of a question, a single frozen model-generated answer, and a set of binary evaluation criteria authored by Subject Matter Experts (SMEs). Each criterion specifies a concrete requirement on the answer and is labeled as either met or not met. A question-level score is calculated as a fraction of criteria satisfied. The LLM judging system is provided only with the question, answer, and criteria and has no access to external tools, retrieval systems, or additional domain knowledge. 
We perform 100 experiment runs for each evaluation mechanism. A unique run identifier (UUID) was prefixed to each Gemini prompt. The UUID is syntactically uniform and semantically irrelevant. Section~\ref{sec:results} explains the resulting call counts after introducing the dataset and the mechanisms.

We calculate each question score as follows:
\begin{equation}
\label{eq:score}
\text{score}(q) = \frac{1}{N_q} \sum_{i=1}^{N_q}
\begin{cases}
1, & \text{if criterion}_i \text{ is met} \\
0, & \text{otherwise}
\end{cases}
\end{equation}

Lastly, the total score for the evaluation run is an average of the question scores.

\paragraph{Running Example}
\label{sec:running-example}

To make the differences between evaluation mechanisms concrete, we introduce a simple, illustrative example.

\paragraph{Question}
How to reset password to my service account?

\paragraph{Answer}
You can reset the service account password by running the \texttt{reset-password} command for the service account. After the reset, update any dependent services to use the new secret.

\paragraph{Binary Criteria}
\begin{enumerate}
    \item \textbf{Statement present:} The answer explicitly mentions the correct password reset command.
    \item \textbf{Prohibited Content (Absence):} The answer contains no information about resetting user credentials.
    \item \textbf{Link:} The answer includes a link: "https://our-internal-documentation.our-company.com/resetting-service-account-password"
\end{enumerate}

A human annotator labels Criteria 1 and 2 as met, and Criteria 3 as not met, giving a ground-truth score of $2/3$.

\section{Domain and dataset}
\label{sec:dataset-overview}
The study uses 63 production-grade questions from a deployed enterprise quality gate. Each question has one frozen model-generated answer, giving 63 question--answer pairs. Subject Matter Experts (SMEs) authored 182 binary criteria (1--17 per question) to assess whether each answer matches how the anonymized company platform operates. Questions are either real user questions or synthetic checks of specific information-retrieval and answer-processing behavior. The following subsections give the dataset size, anonymization, prompt, and labeling details.

\label{sec:dataset}
\paragraph{Dataset size}
The studied dataset contains 63 questions and 182 criteria. The dataset-size context and the medical scoping review are given in Section~\ref{sec:related-benchmarks}.

\subsection{Dataset anonymization}
Each question, answer, and criterion was fully anonymized and replaced with a unique placeholder. These fields can contain proprietary information about the [ANONYMISED-COMPANY] domain; disclosure could infringe intellectual-property rights or compromise platform security.

\subsection{Dataset characteristics}
\label{sec:dataset-characteristics}
Because the domain is company-specific, the results require domain knowledge even without anonymization. We therefore report criterion categories to support interpretation.

SMEs assigned the criteria to categories to show the composition of the dataset.

\begin{itemize}
  \item \textbf{Statement Present:} requires a specific factual or procedural statement.
  \item \textbf{Multiple Statements Present:} requires multiple points.
  \item \textbf{Source Link:} requires a link to an approved source.
  \item \textbf{Code Snippet:} requires a command/configuration fragment.
  \item \textbf{Follow-up Request Present:} requires requesting missing info.
  \item \textbf{Prohibited Content (Absence):} forbids unsafe/prohibited guidance.
\end{itemize}

Additionally, SMEs labelled each criterion as ``easy'' or ``difficult'' to indicate subjective assessment difficulty. Table~\ref{tab:groundtruth} gives the resulting distribution of SME labels across the 182 criteria; it is strongly imbalanced toward \emph{met}, which is why Section~\ref{sec:criterion-metrics} reports chance-corrected agreement rather than raw agreement.

The criterion type is not supplied to the judge and does not change an evaluation mechanism. We use the categories only to interpret judge--SME disagreement.

\begin{table}[!ht]
\centering
\caption{SME ground-truth labels for the 182 binary criteria in the enterprise dataset. ``Met'' means that the frozen answer satisfies the criterion.}
\label{tab:groundtruth}
\begin{tabular}{|l|r|r|}
\hline
SME label & Count & Percentage (\%) \\\hline
True  & 147 & 80.77 \\\hline
False & 35  & 19.23 \\\hline
\end{tabular}
\end{table}

\subsection{Prompts}
Research suggests that small changes, such as rephrasing \cite{yang2024consiseval}, can affect generated output. For content-based criteria, extensive instructions have a minor effect \cite{murugadoss2025evaluating}. To limit prompt-induced bias, we keep the instructions minimal and vary only the required output structure. Each prompt includes:
\begin{enumerate}
\item the judge role (``You are an Evaluator LLM - you check whether an answer to a question meets a given set of criteria.''); and
\item a mechanism-specific task definition (for example, ``You provide a single numeric value equal to the number of criteria that are met.''); and
\item a mechanism-specific JSON output definition, for example:
\end{enumerate}
\begin{verbatim}
{{
   "score": <final score for the question, float between 0.0 and 1.0>
}}
\end{verbatim}
The prompt templates for each evaluation mechanism are available in Appendix~A.

\subsection{Ground truth labeling}
To isolate evaluation-mechanism effects from generation variability, we froze the evaluated answers. A primary SME labelled each criterion as met or not met against these answers to form the ground-truth dataset. Four additional SMEs reviewed the set, confirming 98\% of labels without changes; majority voting resolved the remaining 2\%. The same frozen answer set was used for all judge runs.

\subsection{Judge models and access}
\label{sec:judges}
Two judges are evaluated, from different providers and of different sizes: Gemini (\texttt{google/gemini-2.5-flash}, executed 10 January 2026) and Sonnet (\texttt{anthropic/claude-sonnet-4.6}, executed 5 September 2026). Both were restricted to the (Question, Answer, Criteria) triplet, with no external tools, retrieval corpus or additional documents. Each judge used the same frozen answers, criteria, four mechanisms, prompts, and $R=100$ runs per mechanism. The Sonnet runs test whether the observed comparison between mechanisms recurs under a different judge and setup.

The Gemini and Sonnet runs are separated by roughly eight months. The dataset, criteria, prompts and analysis were identical across them --- the answers were frozen before either judge was run --- but the endpoints were not accessed contemporaneously, and providers revise hosted models without changing the name under which they are served. Gemini's results should therefore be read as characterising that endpoint as accessed in January 2026, not as a standing property of the model identifier. This is an uncontrolled factor we can report but not remove, and Section~\ref{sec:model-generation} treats it alongside the other respects in which the two judges differ.

\paragraph{A response-format asymmetry.} We called the judges through Vertex AI's OpenAI-compatible endpoint, whose \texttt{response\_format} schema enforcement supports Gemini but not Anthropic Claude; Claude's documented structured-output interface instead uses \texttt{output\_config.format} through \texttt{:rawPredict} \cite{googlecloud2026openai-compatible,googlecloud2026claude-structured-output}. Consequently, Gemini JSON output was schema-enforced while Sonnet JSON was prompt-requested, and Sonnet's aggregated calls included a short justification and emitted $35$--$44$ more recorded candidate-output tokens per call; Section~\ref{sec:hyperparameters} gives the available configuration details.

\section{Evaluation mechanisms}
For all mechanisms, we score the same question and frozen answer against that question's SME-authored criteria. The mechanisms differ only in the form and granularity of the judge output. For Aggregated-Score, Aggregated-Count, and Batched, one call contains the task definition, question, answer, and full criterion list. Per-Criterion uses the same content but sends one criterion per call. We use the labels \emph{Aggregated-Score}, \emph{Aggregated-Count}, \emph{Batched}, and \emph{Per-Criterion} consistently throughout.

Using the running example from Section~\ref{sec:running-example}, we show how the same answer is scored differently depending on the evaluation mechanism.

\subsection{Aggregated-Score}

The judge returns a scalar in $[0,1]$, intended to represent the fraction of criteria satisfied. For this mechanism only, we normalize the score by rounding it to the criterion grid.

\paragraph{Score discretization (rounding).}
\label{sec:agg-score-rounding}
The judge returns a continuous scalar $\hat{s}\in[0,1]$ designed to represent the fraction of criteria satisfied.
However, the corresponding ground-truth score for a question with $N_q$ binary criteria lies on the discrete grid
$\{0, \tfrac{1}{N_q}, \tfrac{2}{N_q}, \ldots, 1\}$.
To make the scalar output comparable to count-based mechanisms, we round the score to the nearest multiple of $1/N_q$:
\begin{equation}
\label{eq:aggregated_score_rounding}
\hat{s}_{\mathrm{disc}} \;=\; \frac{\mathrm{round}\!\left(\hat{s}\cdot N_q\right)}{N_q}.
\end{equation}
This ensures that the Aggregated-Score output corresponds to the number of satisfied criteria (scaled by $N_q$),
which matches the discrete nature of the checklist-based evaluation.

\paragraph{Example.}
Using the running example from Section~\ref{sec:running-example}, the judge returns a scalar score in $[0,1]$ intended to represent the fraction of criteria satisfied:
\begin{verbatim}
{
  "score": 0.6667
}
\end{verbatim}
After rounding to the criterion grid, $\hat{s}=2/3$.

\subsection{Aggregated-Count}
The judge returns an integer count of satisfied criteria. We convert this count to a score by dividing it by $N_q$, the number of criteria for question $q$.

\paragraph{Example.}
Using the running example from Section~\ref{sec:running-example} ($N_q=3$), the judge returns an integer equal to the number of criteria met:
\begin{verbatim}
{
  "score": 2
}
\end{verbatim}
We convert this to a normalized per-question score by dividing by $N_q$, giving $\hat{s}=2/3$.

\subsection{Batched}

The judge returns one Boolean verdict per criterion. We derive the question score by counting the \texttt{true} verdicts and dividing by $N_q$.

\paragraph{Example.}
For the running example (3 criteria), the judge returns one boolean per criterion as a JSON array of objects:
\begin{verbatim}
[
  { "score": true  },
  { "score": true  },
  { "score": false }
]
\end{verbatim}
We compute the per-question score by counting the \texttt{true} values (2) and dividing by $N_q=3$, resulting in $\hat{s}=2/3$.

\subsection{Per-Criterion}
Unlike Batched, Per-Criterion isolates each decision in its own call, reducing possible inter-criterion interference at the cost of more API calls.

Each call contains a single criterion. The judge returns a Boolean verdict; we aggregate the verdicts, count the \texttt{true} values, and divide by $N_q$.

\paragraph{Example.}
Each criterion is evaluated in a separate call, and each call returns a JSON object:
\begin{verbatim}
{ "score": true }
\end{verbatim}
For the running example, the three calls return \texttt{true}, \texttt{true}, \texttt{false}; we aggregate them to obtain $\hat{s}=2/3$.

Table~\ref{tab:mechanisms_glance} summarizes the four mechanisms after their definitions.
\begin{table*}[!ht]
\centering
\caption{Four LLM-as-a-judge mechanisms evaluated in this study. Each row states the judge output, the number of calls per question, and the conversion to the per-question score; $N_q$ is the number of SME-authored binary criteria for question $q$.}
\label{tab:mechanisms_glance}
\begin{tabular}{|l|l|c|l|}
\hline
Mechanism & Judge output & \scriptsize{Calls/question} & Score derivation \\
\hline
Aggregated-Score & Scalar score in $[0,1]$ & 1 & Round to $\{0,\tfrac{1}{N_q},\dots,1\}$ \\\hline
Aggregated-Count & Integer count in $\{0,\dots,N_q\}$ & 1 & Divide by $N_q$ \\\hline
Batched & $N_q$ Boolean verdicts & 1 & Count \texttt{true} / $N_q$ \\\hline
Per-Criterion & One Boolean verdict & $N_q$ & Count \texttt{true} / $N_q$ \\\hline
\end{tabular}
\end{table*}

\subsection{Evaluation hyperparameters}
\label{sec:hyperparameters}
The Gemini calls used the Python OpenAI SDK \cite{openai2025openai-python} through an OpenAI-compatible endpoint. Their recorded request configuration sets temperature to 0, \texttt{top\_p} to 1, and supplies a seed for each run; question order was randomized per run. Four configuration details are unavailable: whether the Vertex AI service honoured the Gemini seed, Sonnet's corresponding request configuration, either judge's thinking configuration, and whether Gemini's recorded candidate-output tokens include billed thinking tokens. Thus, comparisons between Gemini and Sonnet describe the recorded judge setups rather than an isolated model effect.

\section{Measuring human-agreement and stability}
\label{sec:measuring}

\subsection{Notation}
\label{sec:notation}

We evaluate $n=63$ questions. Question $q$ carries $N_q$ SME-authored binary criteria indexed $i=1,\dots,N_q$, with $\sum_q N_q = 182$. We write:

\begin{itemize}
\item $g_{q,i}\in\{0,1\}$ for the SME label of criterion $i$ of question $q$, where $1$ denotes \emph{met};
\item $y_q=\frac{1}{N_q}\sum_{i=1}^{N_q} g_{q,i}$ for the SME score of question $q$ (Eq.~\ref{eq:score});
\item $R=100$ for the number of evaluation runs;
\item $\hat{g}^{(r)}_{q,i}\in\{0,1\}$ for the judge's verdict on criterion $i$ of question $q$ in run $r$, which exists only for the two mechanisms that expose criterion-level decisions;
\item $s^{(r)}_q\in[0,1]$ for the judge's score for question $q$ in run $r$.
\end{itemize}

How $s^{(r)}_q$ is obtained differs by mechanism. Aggregated-Score returns it directly. Aggregated-Count returns an integer $c^{(r)}_q$ and we set $s^{(r)}_q=c^{(r)}_q/N_q$. Batched and Per-Criterion return individual verdicts, from which the question score is derived:
\begin{equation}
s^{(r)}_q \;=\; \frac{1}{N_q}\sum_{i=1}^{N_q}\hat{g}^{(r)}_{q,i}.
\label{eq:derived-score}
\end{equation}
The two decomposition mechanisms therefore differ in how the verdicts are \emph{obtained} --- one call per question, or one call per criterion --- and not in how they are combined. Eq.~\ref{eq:derived-score} is verified against every stored record rather than assumed.

We write $\bar{s}_q=\frac{1}{R}\sum_{r=1}^{R}s^{(r)}_q$ for the score of question $q$ averaged over runs.

\paragraph{Discretization.} SME scores lie on the grid $\{0,\tfrac{1}{N_q},\dots,1\}$. We write
\begin{equation}
D_q(s)\;=\;\frac{\operatorname{round}(s\,N_q)}{N_q}
\label{eq:discretize}
\end{equation}
for the projection of a score onto that grid. $D_q$ is the operation introduced in Section~\ref{sec:agg-score-rounding}. It is the identity for Aggregated-Count, Batched and Per-Criterion, whose outputs are multiples of $1/N_q$ by construction, and is applied once, at analysis time; Section~\ref{sec:quantization} quantifies how much it changes.

\subsection{Question-level agreement}
\label{sec:question-metrics}

\paragraph{Agreement rate.} The agreement indicator for question $q$ in run $r$ is
\begin{equation}
a^{(r)}_q \;=\; \mathbb{1}\!\left[D_q\!\left(s^{(r)}_q\right)=y_q\right],
\label{eq:agreement}
\end{equation}
and the agreement rate of run $r$ is $A^{(r)}=\frac{1}{n}\sum_{q=1}^{n}a^{(r)}_q$. We report the mean, standard deviation, minimum, maximum and mode of $A^{(r)}$ over the $R$ runs.

\paragraph{Mean absolute error.} Two estimators are available, and they are not the same quantity. The first computes the error within a run and then averages over runs:
\begin{equation}
\mathrm{MAE}_{\text{run}} \;=\; \frac{1}{R}\sum_{r=1}^{R}\frac{1}{n}\sum_{q=1}^{n}\left|D_q\!\left(s^{(r)}_q\right)-y_q\right|.
\label{eq:mae-run}
\end{equation}
The second averages the prediction over runs first, and then takes a single error per question:
\begin{equation}
\mathrm{MAE}_{\text{avg}} \;=\; \frac{1}{n}\sum_{q=1}^{n}\left|D_q\!\left(\bar{s}_q\right)-y_q\right|.
\label{eq:mae-avg}
\end{equation}
Eq.~\ref{eq:mae-avg} averages away run-to-run variation before it is measured, so a judge that is wrong in opposite directions on successive runs is scored as correct. Eq.~\ref{eq:mae-run} preserves that variation and admits a standard deviation across runs. We treat $\mathrm{MAE}_{\text{run}}$ as primary and report both (Section~\ref{sec:mae}), because the difference between them is itself informative about stability.

\paragraph{Correlation.} We report the Pearson correlation between $(\bar{s}_q)_{q=1}^{n}$ and $(y_q)_{q=1}^{n}$. Unlike the agreement rate, it does not require the prediction to fall exactly on the SME grid, and unlike MAE it is invariant to affine rescaling, so it measures whether a mechanism ranks questions as the SME does even where it is miscalibrated in level.

\subsection{Criterion-level agreement}
\label{sec:criterion-metrics}

For the two decomposition mechanisms we compare $\hat{g}^{(r)}_{q,i}$ to $g_{q,i}$ directly. Raw agreement is a poor summary here: $147$ of the $182$ criteria are labelled met, so a judge that answers \emph{met} unconditionally already agrees on $80.8\%$ of criteria. We therefore report Cohen's $\kappa$, which corrects for agreement expected by chance,
\begin{equation}
\kappa \;=\; \frac{p_o-p_e}{1-p_e},
\label{eq:kappa}
\end{equation}
where $p_o$ is observed agreement and $p_e$ the agreement expected from the two raters' marginals. $\kappa$ is computed \emph{within} each run over the criteria in scope and then summarized over the $R$ runs, so that run-to-run variation is visible rather than averaged away before the statistic is formed. Where $p_e=1$, $\kappa$ is undefined and we record $1$ if the raters agree everywhere and $0$ otherwise.

Because $\kappa$ compresses both error directions into one number, we additionally report the two error rates separately: the false-negative rate on criteria the SME labelled met, and the false-positive rate on criteria the SME labelled not met (Section~\ref{sec:error-structure}).

\subsection{Choice of metrics}
\label{sec:metric-choice}

No single measure is standard for checklist-style LLM-as-a-judge evaluation, and surveys of the area report a fragmented picture \cite{Chang2024SurveyLLMEval}. Our selection follows the two conventions that are established. For judgements that are categorical and compared against a human reference, inter-rater agreement corrected for chance is the usual instrument, and $\kappa$ is what comparable LLM-as-a-judge studies report \cite{zheng2023judging,lee2025checkeval}. For the derived numeric score, correlation with the human score is the measure used by continuous scalar judges such as G-Eval \cite{liu-et-al:geval}; we report it so that our per-question scores remain comparable to that literature despite being built from binary decisions.

We report agreement rate and MAE in addition because neither of the above is sufficient for the operational question the mechanism exists to answer. Correlation is invariant to a systematic offset, and $\kappa$ is defined only for the two mechanisms that emit criterion-level verdicts, whereas a quality gate acts on the absolute score. MAE measures how far the score is from the SME's in the unit the gate uses, and the agreement rate measures how often it is exactly right. The metrics are deliberately of two kinds: question-level measures are the only ones defined for all four mechanisms and so carry the primary comparison, while criterion-level measures are reported for the two decomposition mechanisms, where they localize \emph{which} judgements differ.

\subsection{Uncertainty and significance}
\label{sec:significance-method}

Every mean we report carries a standard deviation, and every comparison a test. Because all four mechanisms score the same frozen answers against the same criteria, all comparisons are paired.

\paragraph{Confidence intervals for correlations.}
\label{sec:ci-method}
Intervals for Pearson's $r$ are constructed with the Fisher $z$ transform: $z=\operatorname{artanh}(r)$ is approximately normal with standard error $1/\sqrt{n-3}$, the interval is formed as $z\pm z_{1-\alpha/2}\,\mathrm{SE}$, and its endpoints are mapped back with $\mathit{tanh}$. We report $\alpha=0.05$.

\paragraph{Comparing two mechanisms.} Each item --- a question, or a criterion --- is scored once per mechanism by majority vote over the $R$ runs, and the two mechanisms are paired on that item. We then apply the exact McNemar test, which conditions on the discordant pairs: the items one mechanism gets right and the other does not. Items both mechanisms get right, or both get wrong, carry no information about a difference between them and are excluded by construction. Across a family of comparisons we report Holm step-down adjusted $p$-values alongside the unadjusted ones.

\paragraph{Comparing all four mechanisms.} We use the Friedman test on the per-question absolute error, with Kendall's $W$ as the effect size.

\paragraph{Interval for $\Delta\kappa$.} A difference in $\kappa$ between two mechanisms has no closed-form interval here, because the same criteria are judged by both. We use a percentile bootstrap over criteria, resampling the $182$ criteria with replacement and recomputing both $\kappa$ values on each resample. Criteria are the resampling unit deliberately: resampling runs would describe only the judge's run-to-run noise, not the uncertainty that comes from having assembled this particular set of $182$ criteria.

\subsection{Stability}
\label{sec:stability-method}

For each question we take the standard deviation across the $R$ runs, and then summarize the $n$ resulting values. Two quantities are reported because they answer different questions. The dispersion of the \emph{score},
\begin{equation}
\sigma_q \;=\; \operatorname{sd}_{r}\!\left(s^{(r)}_q\right),
\label{eq:sigma-score}
\end{equation}
measures how much the number a downstream gate consumes moves between runs. The dispersion of the \emph{agreement indicator}, $\operatorname{sd}_r(a^{(r)}_q)$, measures how often that movement crosses the SME value and so changes the verdict. A mechanism can be unstable in score while stable in verdict, and the two must not be conflated.

\subsubsection{Ensuring robustness of the evaluation}
Small changes to a prompt, down to a single character, can measurably change the generated output \cite{alahmari2026llmrobustness,ouyang2024stabilitychatgpt_electronics}. To stress-test the comparison against this effect, the prompt of each run is prefixed with that run's UUID. We treat the prefix as an \emph{intentional, semantics-preserving perturbation}: it carries no information about the task, so any resulting variation is attributable to the judge's sensitivity rather than to a change in what was asked.

\section{Results}
\label{sec:results}

Because Gemini and Sonnet were run under different setups (Section~\ref{sec:judges}), we report their results separately. Sections~\ref{sec:agreement} to~\ref{sec:stability} report Gemini; Section~\ref{sec:second-judge} reports Sonnet and then compares the two.

All tables are generated directly from the run artifacts by the analysis pipeline released with this paper; none of the values are transcribed by hand.

For each run, Aggregated-Score, Aggregated-Count, and Batched make one call for each of the 63 questions. Per-Criterion makes one call for each of the 182 criteria. These counts follow directly from the dataset structure in Section~\ref{sec:dataset-overview}.

\subsection{Agreement with SME Scores}
\label{sec:agreement}

Table~\ref{tab:agreement_rate} reports the agreement rate of Eq.~\ref{eq:agreement}: for each run, the fraction of the 63 questions whose discretized judge score equals the SME score, summarized over the $R=100$ runs.

\begin{table}[!ht]
\centering
\caption{Per-question agreement with SME scores, by evaluation mechanism. A question agrees when the judge score, discretized to the nearest multiple of $1/N_q$ (Eq.~\ref{eq:aggregated_score_rounding}), equals the SME score $y_q$. Statistics are over $R=100$ runs of the 63-question set; Mean carries the standard deviation across runs in parentheses. Mode is the most frequent per-run agreement rate and Freq.\ its relative frequency.}
\label{tab:agreement_rate}
\begin{tabular}{|l|r|r|r|r|r|}
\hline
Mechanism & Min & Mean (SD) & Max & Mode & Freq. \\\hline
Aggregated-Score & 0.8571 & 0.8879 (0.0137) & 0.9206 & 0.8889 & 0.41 \\\hline
Aggregated-Count & 0.8730 & 0.8890 (0.0144) & 0.9206 & 0.8889 & 0.37 \\\hline
Batched & 0.8571 & 0.8881 (0.0166) & 0.9365 & 0.8730 & 0.38 \\\hline
Per-Criterion & 0.8730 & 0.9108 (0.0127) & 0.9524 & 0.9206 & 0.45 \\\hline
\end{tabular}
\end{table}

Per-Criterion attains the highest mean agreement, $0.9108$, ahead of Aggregated-Count ($0.8890$), Batched ($0.8881$) and Aggregated-Score ($0.8879$). The three trailing mechanisms are separated by $0.0011$, which is an order of magnitude smaller than the standard deviation of any of them across runs. Section~\ref{sec:significance} tests whether any of these gaps is distinguishable from zero.

\subsection{Mean Absolute Error}
\label{sec:mae}

Table~\ref{tab:mae} reports both estimators defined in Section~\ref{sec:question-metrics}.

\begin{table}[!ht]
\centering
\caption{Mean absolute error against SME per-question scores, by evaluation mechanism, under both estimators of Section~\ref{sec:mae}. $\mathrm{MAE}_{\text{run}}$ (Eq.~\ref{eq:mae-run}) averages the error within a run and then over $R=100$ runs, and carries the standard deviation across runs; $\mathrm{MAE}_{\text{avg}}$ (Eq.~\ref{eq:mae-avg}) averages the prediction over runs before taking the error. Lower is better.}
\label{tab:mae}
{\tighttab
\begin{tabular}{|l|r|r|r|r|}
\hline
Mechanism & $\mathrm{MAE}_{\text{run}}$ (SD) & Min & Max & $\mathrm{MAE}_{\text{avg}}$ \\\hline
Aggregated-Score & 0.0515 (0.0058) & 0.0304 & 0.0605 & 0.0542 \\\hline
Aggregated-Count & 0.0513 (0.0048) & 0.0353 & 0.0578 & 0.0552 \\\hline
Batched & 0.0512 (0.0068) & 0.0300 & 0.0657 & 0.0552 \\\hline
Per-Criterion & 0.0469 (0.0054) & 0.0212 & 0.0595 & 0.0450 \\\hline
\end{tabular}
}
\end{table}

Under $\mathrm{MAE}_{\text{run}}$ (Eq.~\ref{eq:mae-run}) the ordering matches the agreement rate: Per-Criterion is lowest at $0.0469$, and the other three fall within $0.0003$ of one another. The standard deviations across runs, between $0.0048$ and $0.0068$, are larger than the gaps separating the three aggregated and batched mechanisms.

The two estimators do not agree on the size of the effect, and the difference is instructive. $\mathrm{MAE}_{\text{avg}}$ (Eq.~\ref{eq:mae-avg}) is \emph{higher} than $\mathrm{MAE}_{\text{run}}$ for the three mechanisms whose errors are stable across runs, and \emph{lower} for Per-Criterion, whose run-to-run movement partly cancels when averaged. Reporting only $\mathrm{MAE}_{\text{avg}}$ would therefore overstate the advantage of the mechanism with the most run-to-run variation, which is the opposite of what a stability-aware comparison should do.

\subsection{Pearson correlation ($n=63$)}
\label{sec:pearson}

Table~\ref{tab:pearson} reports the correlation for each mechanism.

\begin{table}[!ht]
\centering
\caption{Pearson correlation between run-averaged judge scores $\bar{s}_q$ and SME per-question scores $y_q$ over $n=63$ questions, by evaluation mechanism, with two-sided $p$ and 95\% confidence intervals from the Fisher $z$ transform (Section~\ref{sec:ci-method}).}
\label{tab:pearson}
{\tighttab
\begin{tabular}{|l|r|r|r|r|r|}
\hline
Mechanism & $n$ & $r$ & $p$ & CI low & CI high \\\hline
Aggregated-Score & 63 & 0.9069 & $1.40\times 10^{-24}$ & 0.8502 & 0.9428 \\\hline
Aggregated-Count & 63 & 0.9033 & $4.23\times 10^{-24}$ & 0.8446 & 0.9406 \\\hline
Batched & 63 & 0.9090 & $7.36\times 10^{-25}$ & 0.8534 & 0.9441 \\\hline
Per-Criterion & 63 & 0.9081 & $9.82\times 10^{-25}$ & 0.8520 & 0.9435 \\\hline
\end{tabular}
}
\end{table}

All four mechanisms correlate with the SME scores at $r\approx0.90$, and the four confidence intervals overlap almost completely. Correlation does not separate the mechanisms: it is insensitive to the calibration differences that the agreement rate and MAE are designed to detect, and we report it for comparability with the continuous-score literature rather than as evidence of a difference.

\subsection{Criterion-level agreement}
\label{sec:criterion-agreement}

For Batched and Per-Criterion we compare the $182$ individual verdicts to the SME labels. Table~\ref{tab:overall-kappa} reports Cohen's $\kappa$ over all criteria.

\begin{table}[!ht]
\centering
\caption{Cohen's $\kappa$ between judge and SME criterion verdicts over all 182 criteria, for the two mechanisms that expose criterion-level decisions. $\kappa$ is computed within each run and summarized over $R=100$ runs; Mean carries the standard deviation across runs. $\Delta\mu$ is the difference in means, Per-Criterion minus Batched.}
\label{tab:overall-kappa}
\begin{tabular}{|l|r|r|r|r|}
\hline
Mechanism & Mean (SD) & Min & Max & \# Criteria \\\hline
Batched & 0.848 (0.020) & 0.799 & 0.906 & 182 \\\hline
Per-Criterion & 0.875 (0.015) & 0.832 & 0.926 & 182 \\\hline
$\Delta\mu$ (Per $-$ Batched) & +0.027 & -- & -- & -- \\\hline
\end{tabular}
\end{table}

Per-Criterion attains the higher mean $\kappa$, $0.875$ against $0.848$, a difference of $\Delta\mu=+0.027$. Both means carry standard deviations across runs of $0.015$ to $0.020$, so the difference is of the same order as the run-to-run variation of either mechanism. Section~\ref{sec:significance} bounds it directly.

Tables~\ref{tab:criterion-type-kappa} and~\ref{tab:difficulty-kappa} break the same comparison down by the SME metadata of Section~\ref{sec:dataset-characteristics}.

\begin{table}[!ht]
\centering
\caption{Cohen's $\kappa$ between judge and SME criterion verdicts by criterion type, for the two decomposition mechanisms. $n$ is the number of criteria of that type; $\kappa$ is computed per run and summarized over $R=100$ runs. Rows are ordered by $n$, and the two largest types carry 151 of the 182 criteria.}
\label{tab:criterion-type-kappa}
{\tighttab
\begin{tabular}{|l|r|r|r|r|}
\hline
Criterion type & $n$ & Batched: Mean (SD) & Per-Criterion: Mean (SD) & $\Delta\mu$ \\\hline
Statement Present & 98 & 0.767 (0.030) & 0.798 (0.023) & +0.031 \\\hline
Source Link & 53 & 0.958 (0.034) & 0.992 (0.023) & +0.034 \\\hline
Code Snippet & 11 & 1.000 (0.000) & 1.000 (0.000) & +0.000 \\\hline
Prohibited Content (Absence) & 9 & 1.000 (0.000) & 1.000 (0.000) & +0.000 \\\hline
Multiple Statements Present & 6 & 1.000 (0.000) & 0.990 (0.100) & -0.010 \\\hline
Follow-up Request Present & 5 & 1.000 (0.000) & 1.000 (0.000) & +0.000 \\\hline
\end{tabular}
}
\end{table}

\begin{table}[!ht]
\centering
\caption{Cohen's $\kappa$ between judge and SME criterion verdicts by SME-assigned difficulty, for the two decomposition mechanisms. $n$ is the number of criteria at that difficulty. The Difficult subgroup contains only 14 criteria, so its estimates are correspondingly imprecise and should not be read as a stable difference between mechanisms.}
\label{tab:difficulty-kappa}
{\tighttab
\begin{tabular}{|l|r|r|r|r|}
\hline
Difficulty & $n$ & Batched: Mean (SD) & Per-Criterion: Mean (SD) & $\Delta\mu$ \\\hline
Easy & 168 & 0.948 (0.015) & 0.969 (0.014) & +0.021 \\\hline
Difficult & 14 & 0.101 (0.105) & 0.163 (0.058) & +0.062 \\\hline
\end{tabular}
}
\end{table}

Both mechanisms are perfect or near-perfect on the four mechanically checkable types --- Code Snippet, Prohibited Content, Follow-up Request and, for Per-Criterion, Source Link. All of the disagreement lives in \emph{Statement Present}, the largest group at $98$ criteria and the only type requiring a semantic judgement about whether a claim is actually made. The difficulty split points the same way, but must be read with care: the Difficult subgroup contains $14$ criteria, and its $\kappa$ estimates carry standard deviations of $0.06$ to $0.11$ on a statistic bounded by $1$. We report it for completeness and draw no conclusion from the difference between mechanisms within it.

\subsection{The effect of discretization}
\label{sec:quantization}

Section~\ref{sec:agg-score-rounding} projects judge scores onto the SME grid. Because this step has been raised as a possible source of measurement error, we quantify what it does (Table~\ref{tab:quantization}).

\begin{table}[!ht]
\centering
\caption{Effect of discretizing judge scores to the $1/N_q$ grid (Eq.~\ref{eq:aggregated_score_rounding}). Moved is the percentage of the 6{,}300 per-question predictions the rounding changes at all; Distinct is the number of distinct scores the judge emitted. MAE and agreement are shown with the raw and the discretized prediction. The three count-based mechanisms emit multiples of $1/N_q$ by construction, so the operation is vacuous for them.}
\label{tab:quantization}
{\tighttab
\begin{tabular}{|l|r|r|r|r|r|r|}
\hline
Mechanism & Moved \% & Distinct & MAE raw & MAE disc. & Agr.\ raw & Agr.\ disc. \\\hline
Aggregated-Score & 8.68 & 22 & 0.0519 & 0.0515 & 82.02 & 88.79 \\\hline
Aggregated-Count & 0.00 & 8 & 0.0513 & 0.0513 & 88.90 & 88.90 \\\hline
Batched & 0.00 & 8 & 0.0512 & 0.0512 & 88.81 & 88.81 \\\hline
Per-Criterion & 0.00 & 7 & 0.0469 & 0.0469 & 91.08 & 91.08 \\\hline
\end{tabular}
}
\end{table}

The operation has no effect on three of the four mechanisms. Aggregated-Count, Batched and Per-Criterion emit multiples of $1/N_q$ by construction, so $D_q$ moves none of their $6{,}300$ predictions. It applies only to Aggregated-Score, and there to $8.68\%$ of predictions: the judge returned only $22$ distinct values across all $6{,}300$ predictions and most of them already lay on the grid, which suggests it is internally counting criteria even when asked for a fraction.

Its effect on MAE is confined to the fourth decimal ($0.0519$ to $0.0515$). Its effect on the agreement rate is much larger ($82.02\%$ to $88.79\%$), but this is mechanical rather than substantive: exact equality against a grid-valued target is unattainable for an off-grid prediction, so without discretization the agreement rate would penalise Aggregated-Score for the format of its output rather than for its accuracy. This asymmetry is a reason to treat MAE and correlation, neither of which needs discretization, as the primary question-level measures, and we do.

\subsection{Statistical significance}
\label{sec:significance}

Sections~\ref{sec:agreement} to~\ref{sec:criterion-agreement} establish a consistent ordering. This section asks whether the differences are separable from zero on a dataset of this size. Table~\ref{tab:significance} reports the paired comparisons.

\begin{table}[!ht]
\centering
\caption{Exact McNemar tests between evaluation mechanisms. Each item is scored once per mechanism by majority vote over $R=100$ runs, and the two mechanisms are paired on that item. Discordant gives the counts of items the first mechanism alone gets right and the second alone gets right; the test uses only these. $p$ is the two-sided exact binomial value and $p_{\text{Holm}}$ its Holm step-down adjustment over the family of comparisons.}
\label{tab:significance}
{\tighttab
\begin{tabular}{|l|l|r|r|r|r|}
\hline
Comparison & Level & $n$ & Discordant & $p$ & $p_{\text{Holm}}$ \\\hline
Agg.-Count vs.\ Per-Criterion & Question & 63 & 0 / 3 & 0.250 & 1.000 \\\hline
Batched vs.\ Per-Criterion & Question & 63 & 0 / 3 & 0.250 & 1.000 \\\hline
Agg.-Score vs.\ Per-Criterion & Question & 63 & 0 / 2 & 0.500 & 1.000 \\\hline
Agg.-Count vs.\ Agg.-Score & Question & 63 & 0 / 1 & 1.000 & 1.000 \\\hline
Agg.-Count vs.\ Batched & Question & 63 & 0 / 0 & 1.000 & 1.000 \\\hline
Agg.-Score vs.\ Batched & Question & 63 & 1 / 0 & 1.000 & 1.000 \\\hline
Batched vs.\ Per-Criterion & Criterion & 182 & 0 / 3 & 0.250 & 0.250 \\\hline
\end{tabular}
}
\end{table}

No comparison reaches significance. At question level the largest discordance is $3$ questions out of $63$, giving an exact $p$ of $0.25$ before adjustment and $1.000$ after it. The Friedman test across all four mechanisms on per-question absolute error gives $\chi^2(3)=1.28$, $p=0.73$, with Kendall's $W=0.007$.

The criterion-level comparison is the sharpest illustration. Of the $182$ criteria, Per-Criterion is correct where Batched is wrong on $3$; Batched is correct where Per-Criterion is wrong on none. The whole of $\Delta\kappa=+0.027$ rests on those three criteria, and the exact McNemar $p$ is $0.25$. The percentile bootstrap over criteria (Section~\ref{sec:significance-method}) gives a $95\%$ interval for $\Delta\kappa$ of $[0.000,\,0.127]$, whose lower endpoint touches zero.

We therefore state the result as follows. The ordering of mechanisms is consistent across every question-level and criterion-level measure we compute, and Per-Criterion is first on all of them. The magnitude of the advantage is below the resolution of this dataset: with $182$ criteria of which only $12$ to $16$ are ever judged incorrectly, a difference of a few items cannot be distinguished from sampling variation. Section~\ref{sec:error-structure} explains why so few items carry the comparison.

\subsection{Error structure}
\label{sec:error-structure}

Table~\ref{tab:error_profile} splits criterion-level errors by the SME label and reports how they are distributed across criteria.

\begin{table}[!ht]
\centering
\caption{Criterion-level error rates split by SME label, for the two decomposition mechanisms. An error is a judge verdict that differs from the SME label. Because 147 of 182 criteria are labelled met, an undifferentiated error rate is dominated by the majority class. Errors are also highly concentrated: the fourth column counts criteria on which the judge erred in at least one of 100 runs, and the fifth gives the share of all errors contributed by the five worst criteria. FN rate is the error rate on criteria the SME labelled met, FP rate the error rate on criteria the SME labelled not met.}
\label{tab:error_profile}
{\tighttab
\begin{tabular}{|l|r|r|r|r|}
\hline
Mechanism & FN rate & FP rate & Criteria w/ error & Top-5 share \% \\\hline
Batched & 0.0107 & 0.1869 & 12 / 182 & 60.6 \\\hline
Per-Criterion & 0.0031 & 0.1760 & 16 / 182 & 75.4 \\\hline
\end{tabular}
}
\end{table}

Two features stand out. First, errors are overwhelmingly \emph{false positives}: the judge calls a criterion met when the SME did not, at $17.6\%$ to $18.7\%$, while the converse error occurs at $0.3\%$ to $1.1\%$. Both mechanisms are systematically lenient, and Per-Criterion's advantage in overall $\kappa$ comes almost entirely from reducing the rarer error direction. For a quality gate this asymmetry matters more than the aggregate: a lenient judge passes answers the SME would reject.

Second, errors are extremely concentrated. Of $182$ criteria, only $12$ (Batched) and $16$ (Per-Criterion) are judged incorrectly in even one of $100$ runs, and the five worst criteria account for $61\%$ and $75\%$ of all errors respectively. The remaining criteria are judged correctly in every run by both mechanisms. This is the direct explanation of Section~\ref{sec:significance}: the effective sample for distinguishing two mechanisms is not $182$ items but the dozen or so on which either is ever wrong.

\subsection{Stability}
\label{sec:stability}

Table~\ref{tab:repeatability_instability} reports run-to-run dispersion under both definitions of Section~\ref{sec:stability-method}.

\begin{table}[!ht]
\centering
\caption{Run-to-run dispersion of per-question results, by evaluation mechanism. For each question the standard deviation across $R=100$ runs is computed, and the 63 resulting values are summarized. The left block measures dispersion of the judge score $s_q$; the right block dispersion of the agreement indicator $a_q$, which can move even when the score does not. Std${}=0$ is the percentage of questions with no variation at all.}
\label{tab:repeatability_instability}
{\tighttab
\begin{tabular}{|l|r|r|r|r|r|r|}
\hline
Mechanism & \multicolumn{4}{c|}{Score $s_q$} & \multicolumn{2}{c|}{Agreement $a_q$} \\\hline
 & Mean & P90 & Max & Std$=0$ & Mean & Std$=0$ \\\hline
Aggregated-Score & 0.0123 & 0.0283 & 0.2564 & 84.1 & 0.0353 & 87.3 \\\hline
Aggregated-Count & 0.0132 & 0.0456 & 0.1714 & 85.7 & 0.0386 & 85.7 \\\hline
Batched & 0.0149 & 0.0100 & 0.2727 & 88.9 & 0.0385 & 88.9 \\\hline
Per-Criterion & 0.0144 & 0.0500 & 0.2387 & 82.5 & 0.0393 & 82.5 \\\hline
\end{tabular}
}
\end{table}

Under either definition the four mechanisms are close. Aggregated-Score has the lowest mean dispersion on both measures ($0.0123$ on the score, $0.0353$ on the agreement indicator) and Per-Criterion the highest agreement-indicator dispersion ($0.0393$). The two views nonetheless disagree about Batched: it has the \emph{largest} share of perfectly stable questions ($88.9\%$, against $82.5\%$ for Per-Criterion) and at the same time the \emph{highest} mean score dispersion ($0.0149$). Batched therefore moves on the fewest questions but moves furthest when it does --- a pattern that a single stability number would hide, and the reason we report both the dispersion and the share of questions that never move.

\begin{figure}[!ht]
  \centering
  \includegraphics[width=\columnwidth]{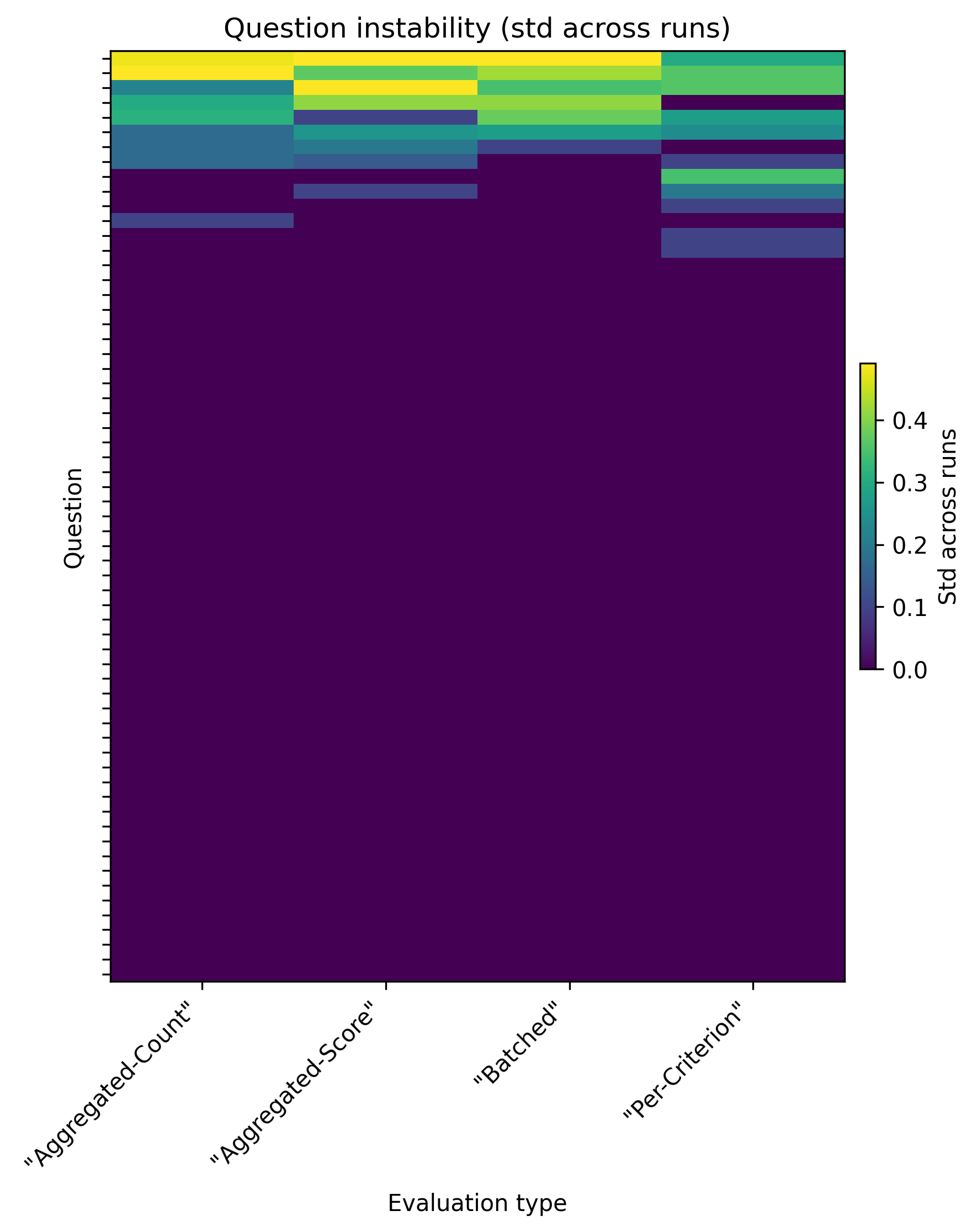}
  \caption{Per-question standard deviation of the judge score across $R=100$ runs, by
  evaluation mechanism. Rows are the 63 questions, ordered by mean dispersion across
  mechanisms; darker cells are more stable. The great majority of rows are uniformly
  dark, showing that instability is confined to a small subset of questions rather than
  spread across the benchmark.}
  \label{fig:instability-heatmap}
\end{figure}

The more useful observation is how concentrated instability is. Between $82.5\%$ and $88.9\%$ of questions show no variation at all under any mechanism, and the entire effect is carried by $14$ questions (Table~\ref{tab:top_unstable}, visualized in Fig.~\ref{fig:instability-heatmap}).

\begin{table}[!ht]
\centering
\caption{The 14 questions with the highest mean across-run standard deviation of the judge score $s_q$, shown per evaluation mechanism. All remaining questions have a mean standard deviation of zero under every mechanism.}
\label{tab:top_unstable}
{\tighttab
\begin{tabular}{|l|r|r|r|r|r|}
\hline
Question & Agg.-Score & Agg.-Count & Batched & Per-Criterion & Mean \\\hline
Question 30 & 0.256 & 0.171 & 0.273 & 0.239 & 0.235 \\\hline
Question 9 & 0.205 & 0.151 & 0.205 & 0.000 & 0.140 \\\hline
Question 41 & 0.062 & 0.093 & 0.185 & 0.120 & 0.115 \\\hline
Question 53 & 0.093 & 0.126 & 0.106 & 0.090 & 0.103 \\\hline
Question 32 & 0.033 & 0.105 & 0.126 & 0.091 & 0.089 \\\hline
Question 61 & 0.070 & 0.086 & 0.000 & 0.050 & 0.052 \\\hline
Question 11 & 0.029 & 0.028 & 0.029 & 0.018 & 0.026 \\\hline
Question 10 & 0.000 & 0.000 & 0.000 & 0.087 & 0.022 \\\hline
Question 57 & 0.003 & 0.000 & 0.000 & 0.066 & 0.017 \\\hline
Question 27 & 0.025 & 0.021 & 0.012 & 0.000 & 0.015 \\\hline
Question 55 & 0.000 & 0.000 & 0.000 & 0.050 & 0.013 \\\hline
Question 50 & 0.000 & 0.050 & 0.000 & 0.000 & 0.013 \\\hline
Question 45 & 0.000 & 0.000 & 0.000 & 0.050 & 0.012 \\\hline
Question 34 & 0.000 & 0.000 & 0.000 & 0.050 & 0.012 \\\hline
\end{tabular}
}
\end{table}

The Gemini scores vary across 100 runs that include a semantically irrelevant UUID prefix. This bounds how much confidence any single Gemini evaluation run deserves, independently of which mechanism produced it.

\subsection{Replication with Sonnet}
\label{sec:second-judge}

Everything above characterises Gemini. This section reports Sonnet on the same items, criteria and prompts, with 100 runs per mechanism. Section~\ref{sec:judges} states the recorded setup difference between the judges.

On the retained metrics, Sonnet agrees with the SME on $93.9\%$ of questions against Gemini's $91.1\%$, has mean absolute error $0.0272$ against $0.0469$, and reaches $\kappa=0.912$ against $0.875$ at criterion level. The differences \emph{between mechanisms} are smaller for Sonnet than for Gemini.

Tables~\ref{tab:agreement_rate_judges} and~\ref{tab:mae_judges} report the two question-level measures for both judges.

\begin{table}[!ht]
\centering
\caption{Per-question agreement with SME scores, by evaluation mechanism and judge, as mean (standard deviation) over $R=100$ runs. A question agrees when the judge score, discretized to the nearest multiple of $1/N_q$, equals the SME score. $^{\dagger}$Gemini JSON output was enforced through an API response schema, while JSON output was requested in the prompt for Sonnet. Its aggregated mechanisms emitted a short free-text justification before their answer (Section~\ref{sec:judges}).}
\label{tab:agreement_rate_judges}
{\tighttab
\begin{tabular}{|l|r|r|}
\hline
Mechanism & Gemini & Sonnet \\\hline
Aggregated-Score$^{\dagger}$ & 0.8879 (0.0137) & 0.9087 (0.0073) \\\hline
Aggregated-Count$^{\dagger}$ & 0.8890 (0.0144) & 0.8913 (0.0057) \\\hline
Batched & 0.8881 (0.0166) & 0.9205 (0.0016) \\\hline
Per-Criterion & 0.9108 (0.0127) & 0.9392 (0.0082) \\\hline
\end{tabular}
}
\end{table}

\begin{table}[!ht]
\centering
\caption{Mean absolute error $\mathrm{MAE}_{\text{run}}$ (Eq.~\ref{eq:mae-run}) against SME per-question scores, by evaluation mechanism and judge, as mean (standard deviation) over $R=100$ runs. Lower is better. $^{\dagger}$Gemini JSON output was enforced through an API response schema, while JSON output was requested in the prompt for Sonnet. Its aggregated mechanisms emitted a short free-text justification before their answer (Section~\ref{sec:judges}).}
\label{tab:mae_judges}
{\tighttab
\begin{tabular}{|l|r|r|}
\hline
Mechanism & Gemini & Sonnet \\\hline
Aggregated-Score$^{\dagger}$ & 0.0515 (0.0058) & 0.0363 (0.0037) \\\hline
Aggregated-Count$^{\dagger}$ & 0.0513 (0.0048) & 0.0451 (0.0028) \\\hline
Batched & 0.0512 (0.0068) & 0.0308 (0.0020) \\\hline
Per-Criterion & 0.0469 (0.0054) & 0.0272 (0.0036) \\\hline
\end{tabular}
}
\end{table}

\paragraph{Per-Criterion gives the best question-level scores for both judges.} Per-Criterion has the highest agreement and lowest MAE for both Gemini and Sonnet. However, no pairwise comparison between judging mechanisms is statistically significant, and the differing experimental setups mean that the two judge runs are not independent confirmations of one effect (Section~\ref{sec:model-generation}).

\paragraph{Criterion-level estimates: $+0.027$ for Gemini and $+0.010$ for Sonnet.}

Table~\ref{tab:overall-kappa-judges} compares the two mechanisms that expose criterion-level verdicts; neither is affected by the response-format asymmetry, so this is a like-for-like comparison. The mean per-run gap that Section~\ref{sec:criterion-agreement} measured for Gemini, $\Delta\mu = +0.027$, is $+0.010$ for Sonnet. Pairing majority verdicts on criteria, Per-Criterion is correct where Batched is wrong on one criterion of $182$ and Batched is correct where Per-Criterion is wrong on one, giving an exact McNemar $p=1.00$. The majority-verdict $\Delta\kappa$ is $-2.012\times10^{-3}$, with a bootstrap interval of $[-0.054577,\,0.048783]$.

\begin{table}[!ht]
\centering
\caption{Cohen's $\kappa$ between judge and SME criterion verdicts over all 182 criteria, by judge, as mean (standard deviation) over $R=100$ runs. Neither mechanism is affected by the response-format asymmetry, so this comparison is like-for-like across judges. $\Delta\mu$ is the difference in means within each judge.}
\label{tab:overall-kappa-judges}
{\tighttab
\begin{tabular}{|l|r|r|}
\hline
Mechanism & Gemini & Sonnet \\\hline
Batched & 0.848 (0.020) & 0.902 (0.009) \\\hline
Per-Criterion & 0.875 (0.015) & 0.912 (0.010) \\\hline
$\Delta\mu$ (Per $-$ Batched) & +0.027 & +0.010 \\\hline
\end{tabular}
}
\end{table}

This is the clearest evidence available on the question the paper set out to answer. Neither judge's criterion-level effect is statistically significant: Gemini's exact McNemar test gives $p=0.25$ (Section~\ref{sec:significance}), and Sonnet's gives $p=1.00$. The effect of Per-Criterion judging is $\Delta\mu=+0.027$ for Gemini and $+0.010$ for Sonnet, and both values should be interpreted with the statistical resolution of this benchmark in mind.

\paragraph{Run-to-run stability differs between judges.}

Table~\ref{tab:stability_judges} reports the comparison. Sonnet's Batched mechanism produced three distinct 63-question score vectors across 100 runs; Aggregated-Count produced two and Per-Criterion five, against 23 to 51 for Gemini. The share of perfectly stable questions is $82.5$--$88.9\%$ for Gemini and $90.5$--$98.4\%$ for Sonnet.

\begin{table}[!ht]
\centering
\caption{Run-to-run stability by evaluation mechanism and judge. Mean $\sigma_q$ (SD) is the mean (standard deviation) across the 63 per-question standard deviations of the judge score over $R=100$ runs; Stable \% the share of the 63 questions that never varied; Distinct the number of distinct 63-question score vectors among the 100 runs, so that $1$ means every run returned an identical set of scores. $^{\dagger}$Gemini JSON output was enforced through an API response schema, while JSON output was requested in the prompt for Sonnet. Its aggregated mechanisms emitted a short free-text justification before their answer (Section~\ref{sec:judges}).}
\label{tab:stability_judges}
{\tighttab
\begin{tabular}{|l|r|r|r|r|r|r|}
\hline
Mechanism & \multicolumn{3}{c|}{Gemini} & \multicolumn{3}{c|}{Sonnet} \\\hline
 & Mean $\sigma_q$ & Stable \% & Distinct & Mean $\sigma_q$ & Stable \% & Distinct \\\hline
Aggregated-Score$^{\dagger}$ & 0.0123 & 84.1 & 51 & 0.0077 & 90.5 & 16 \\\hline
Aggregated-Count$^{\dagger}$ & 0.0132 & 85.7 & 23 & 0.0028 & 98.4 & 2 \\\hline
Batched & 0.0149 & 88.9 & 30 & 0.0021 & 96.8 & 3 \\\hline
Per-Criterion & 0.0144 & 82.5 & 23 & 0.0055 & 95.2 & 5 \\\hline
\end{tabular}
}
\end{table}

Observed instability differs between the two judges: under the retained configurations, Sonnet is nearly stable and Gemini varies more. The stability ordering also differs: Batched has the greatest mean dispersion for Gemini and the smallest for Sonnet.

\paragraph{What Sonnet does not settle.} The recorded response formats differ across judges for the aggregated mechanisms (Section~\ref{sec:judges}), so their cross-judge results require that context. Two judges also remain two: they agree only that Per-Criterion ranks first on every question-level measure, while the order of the other three mechanisms differs between them, and a sample of size two is not evidence that even this holds for judges in general. False positives dominate for both judges, at $17.6$--$18.7\%$ for Gemini and $8.6$--$11.6\%$ for Sonnet; mechanism selection does not remove this pattern.

\subsection{A note on model generation}
\label{sec:model-generation}

The criterion-level effect of Per-Criterion judging is $\Delta\mu = +0.027$ for Gemini and $+0.010$ for Sonnet. Per-Criterion gives the best question-level scores for both judges, while their observed stability differs.

The natural interpretation is that decomposition helps a judge in proportion to how much the judge struggles with the undecomposed task. A weaker judge asked to hold seventeen criteria in mind at once makes errors that the same judge, asked about one criterion at a time, does not; a stronger judge was not making those errors in the first place, so there is less for the decomposition to recover. On that interpretation, the benefit of the mechanism should shrink as judges improve.

This is an interpretation, not a demonstrated result. Two judges are a sample of two, and Section~\ref{sec:judges} gives the setup caveat for their comparison. This design does not identify the cause of the different estimates.

\subsection{Cost and Latency}
\label{sec:cost}

Table~\ref{tab:cost} reports token usage per run and Table~\ref{tab:latency} wall-clock time.

\begin{table}[!ht]
\centering
\caption{Token usage per evaluation run of 63 questions, by evaluation mechanism, as minimum / mean / maximum over $R=100$ runs. Input and output are reported separately because they are priced differently; monetary cost depends on the provider's rate card at the time of use and is discussed in the text rather than tabulated.}
\label{tab:cost}
{\tighttab
\begin{tabular}{|l|r|r|}
\hline
Mechanism & Input tokens (min / mean / max) & Output tokens (min / mean / max) \\\hline
Agg.-Score & 88,373 / 88,636 / 88,877 & 761 / 767 / 791 \\\hline
Agg.-Count & 86,609 / 86,881 / 87,113 & 629 / 631 / 631 \\\hline
Batched & 87,302 / 87,574 / 87,806 & 2,373 / 2,373 / 2,373 \\\hline
Per-Criterion & 274,313 / 275,238 / 275,951 & 1,632 / 1,638 / 1,639 \\\hline
\end{tabular}
}
\end{table}

Per-Criterion consumes roughly $3.1\times$ the recorded input tokens of the other three mechanisms, which is the direct consequence of re-sending the question and answer once per criterion rather than once per question. Recorded candidate-output tokens do not follow the same pattern: Batched emits the most ($2{,}373$ on average) and Aggregated-Count the fewest ($631$), with Per-Criterion in between at $1{,}638$.

Because the configuration details in Section~\ref{sec:hyperparameters} are incomplete, we report recorded input- and candidate-output-token counts rather than a dollar estimate.

\begin{table}[!ht]
\centering
\caption{Wall-clock time in seconds per evaluation run of 63 questions, by evaluation mechanism, over $R=100$ runs. The median is reported alongside the mean because the upper tail reflects provider-side retry and rate-limiting behaviour rather than model latency.}
\label{tab:latency}
{\tighttab
\begin{tabular}{|l|r|r|r|r|}
\hline
Mechanism & Mean (SD) & Min & Median & Max \\\hline
Agg.-Score & 126.3 (7.4) & 112.4 & 125.4 & 154.4 \\\hline
Agg.-Count & 134.3 (9.5) & 116.0 & 133.1 & 160.2 \\\hline
Batched & 143.1 (9.2) & 124.1 & 144.1 & 161.6 \\\hline
Per-Criterion & 184.1 (24.3) & 166.0 & 180.5 & 360.1 \\\hline
\end{tabular}
}
\end{table}

Latency should be read as an operational observation rather than a property of the mechanisms. The runs were executed against a hosted endpoint under normal rate limiting, and the maximum for Per-Criterion ($360$~s) is more than twice its median ($181$~s), which reflects retry behaviour rather than model speed. The median is the more meaningful column.

\section{Discussion}
\label{sec:discussion}

\paragraph{The mechanism has different estimated effects for the two judges.} Per-Criterion ranks first on every question-level measure for both judges. The mean criterion-level difference is $\Delta\mu=+0.027$ for Gemini and $+0.010$ for Sonnet, whose two decomposition mechanisms differ on only two majority-verdict criteria. As Section~\ref{sec:model-generation} explains, this pattern is consistent with decomposition helping a weaker judge more, but the two-judge design cannot demonstrate that interpretation.

\paragraph{Why the comparison is hard to resolve.} Section~\ref{sec:error-structure} gives the reason, and it is a property of the benchmark rather than of the mechanisms. Only $12$ to $16$ of $182$ criteria are ever judged incorrectly, so the effective sample for distinguishing two mechanisms is that dozen, not the full set. This has a practical consequence for anyone building such a benchmark: a criterion that every mechanism answers correctly in every run contributes nothing to a comparison between mechanisms, however much it contributes to measuring the system under test. A benchmark designed to \emph{discriminate between evaluation mechanisms} would need to be deliberately enriched with criteria that are hard to judge, and our criterion-type breakdown indicates where those live --- \emph{Statement Present} items, requiring a semantic judgement about whether a claim is actually made, carry essentially all of the disagreement.

\paragraph{Where decomposition helps.} The criterion-type breakdown (Table~\ref{tab:criterion-type-kappa}) shows both decomposition mechanisms at or near $\kappa=1$ on the four mechanically checkable types. Whatever difference exists between them is confined to \emph{Statement Present} and \emph{Source Link}. For a practitioner this is an actionable result independently of the significance question: if a checklist consists of mechanical checks, the choice of mechanism is close to irrelevant and the cheaper one should be preferred; the choice only becomes interesting when criteria require interpretation.

\paragraph{Both judges are lenient.} The error analysis reveals a systematic asymmetry that the aggregate metrics conceal: errors are almost entirely false positives, at $17.6$--$18.7\%$ on criteria the SME labelled not met, against $0.3$--$1.1\%$ in the other direction. A judge used as a quality gate therefore fails in the direction that passes answers a human would reject. Per-Criterion's advantage in overall $\kappa$ comes mostly from reducing the already-rare false negatives, and it does not fix the leniency.

\paragraph{Recorded token use.} Per-Criterion consumes about $3.1\times$ the recorded input tokens of the alternatives because it re-sends the question and answer per criterion. The recorded candidate-output-token counts differ by mechanism. These are recorded token counts, not a monetary cost comparison (Section~\ref{sec:hyperparameters}).

\paragraph{Stability differs between judges.} The Gemini requests include a semantically irrelevant UUID prefix, and roughly one question in eight varied across runs. For Sonnet, Batched produced three distinct 63-question score vectors across 100 runs, while Aggregated-Count and Per-Criterion produced two and five, respectively; Aggregated-Score produced 16. As noted in Section~\ref{sec:hyperparameters}, these observations describe the two judge runs rather than an isolated model effect. For Gemini, the observed run-to-run variation shows that a single evaluation run is not a reliable measurement.

\paragraph{Effect of discretization.} Projecting scores onto the SME grid has no effect on three of the four mechanisms and touches under $9\%$ of Aggregated-Score's predictions, changing its MAE in the fourth decimal (Section~\ref{sec:quantization}). Asked for a fraction in $[0,1]$, the judge returned only $22$ distinct values across $6{,}300$ predictions, most of them already multiples of $1/N_q$. This output pattern is consistent with counting criteria internally before dividing.

\section{Limitations}
\label{sec:limitations}

\paragraph{Statistical resolution.} The central limitation is the one Section~\ref{sec:significance} quantifies. With 63 questions and 182 criteria, of which only $12$--$16$ are ever judged incorrectly, the benchmark cannot resolve differences of the size observed between mechanisms. Every comparison we report is descriptive. A study designed to establish the effect would need either a substantially larger criterion set or one deliberately enriched with criteria that are hard to judge, and Section~\ref{sec:criterion-agreement} indicates where those are found.

\paragraph{The response-format asymmetry.} Section~\ref{sec:judges} documents the interface constraint and the resulting difference in recorded output. The runs could not be repeated, so this difference remains a feature of the run artifact. The incomplete configuration details in Section~\ref{sec:hyperparameters} preclude attributing the token difference to either judge's thinking configuration or token accounting.

\paragraph{Two judges are a sample of two, and their setups differ.} Per-Criterion ranks first on every question-level measure for both Gemini and Sonnet, although the order of the other three mechanisms differs between them and no pairwise difference is significant; this sample cannot show that the result holds for judges in general. Section~\ref{sec:judges} gives the comparison caveat, and Section~\ref{sec:hyperparameters} gives the additional configuration details. The design does not identify the cause of the different estimates. A comparison across more judges with documented, comparable setups is needed to test their generality.

\paragraph{One domain, one answer per question.} The dataset is a single enterprise knowledge domain, and each question is paired with exactly one frozen answer. Freezing answers isolates the measurement mechanism from generation variability and measures agreement on one point in answer space per question, rather than across the range of answers a system might produce. The criterion distribution is also imbalanced, with $147$ of $182$ criteria labelled met, which is why we report chance-corrected and per-class statistics throughout.

\paragraph{A single primary annotator.} The ground truth was authored by one SME and reviewed by four others, who confirmed the large majority of labels. We report this as a review process rather than as measured inter-annotator agreement, because the review was not designed to yield an agreement statistic. A revised protocol should have multiple annotators label an overlapping subset independently so that $\kappa$ among humans can be reported alongside $\kappa$ between judge and human --- without it, we cannot say how much of the residual disagreement in Section~\ref{sec:error-structure} is judge error and how much is label noise. Several of the criteria on which both judges disagree with the SME in every run are candidates for such a re-examination.

\section{Acknowledgment}
The research presented in this paper received partial funding from Polish Ministry of Science and Higher Education assigned to AGH Unviersity of Krakow. AI tools were used to organise data and edit text of the paper.

\section{Conclusions}
\label{sec:conclusions}

We compared four mechanisms by which an LLM judge can score a binary checklist, holding the answers, the criteria and the prompts fixed, across 100 runs and two judges.

Deciding each criterion in a separate call ranks first on every question-level measure for both judges. This is a descriptive result rather than a statistically established effect: no pairwise comparison between judging mechanisms reaches significance on either judge, and the criterion-level effect of Per-Criterion judging is $+0.027$ for Gemini and $+0.010$ for Sonnet.

The criterion-level effect of Per-Criterion judging is $+0.027$ for Gemini and $+0.010$ for Sonnet (Section~\ref{sec:model-generation}). This pattern is consistent with decomposition helping a weaker judge more, although the two-judge design cannot establish that explanation. Per-Criterion uses around three times the recorded input tokens of the alternatives.

The comparison also yields three additional findings. First, errors concentrate in a small minority of criteria, so a benchmark assembled to measure a \emph{system} is poorly suited to discriminating between \emph{evaluation mechanisms}; the two purposes call for different criterion sets. Second, both judges are systematically lenient, failing in the direction that passes answers a human would reject, and no choice of mechanism corrected this. Third, run-to-run stability under a semantically irrelevant perturbation differs between Gemini and Sonnet, from Sonnet's two to 16 distinct score vectors to one question in eight varying for Gemini; the observed Gemini variation means that a single evaluation run should not be treated as a measurement.

For practitioners building an internal benchmark of this kind, the actionable recommendations are to prefer criterion-level decisions where criteria require interpretation and the cost is acceptable, to report dispersion across repeated runs rather than a single number, and to report error rates separately by class. We release the run artifacts for both judges and the analysis pipeline that produces every table in this paper, so that both the results and the reasoning from them can be checked.


\appendix
\section{Prompt Templates}
\label{app:prompts}

This appendix lists the prompt templates used for the four LLM-as-a-judge scoring mechanisms studied in this paper.
All templates include the same core instruction and differ only in the required output schema and in the granularity of the decomposition.

\paragraph{Placeholders}
\texttt{\{question\}} and \texttt{\{answer\}} are the evaluated question and model answer.
\texttt{\{criteria\_json\_array\}} is a JSON array containing the criteria for a given question (as serialized input passed to the judge).
\texttt{\{criterion\}} is a single criterion (used in the per-criterion mechanism).

\subsection{Aggregated-Count}
\begin{prompt}
run_id: {uuid run identifier}
You are an Evaluator LLM - you check whether an answer to a question meets a given set of criteria. You provide a single numeric value equal to the number of criteria that are met.

Question:
{question}

Answer:
{answer}

Criteria:
{criteria_json_array}

Output the answer as a JSON object, following this structure:
{
   "score": <int, number of criteria met>
}
\end{prompt}

\subsection{Aggregated-Score}
\begin{prompt}
run_id: {uuid run identifier}
You are an Evaluator LLM - you check whether an answer to a question meets a given set of criteria. You provide a single numeric score indicating % of criteria met between 0.0 (no criteria were met) and 1.0 (all criteria were met).

Question:
{question}

Answer:
{answer}

Criteria:
{criteria_json_array}

Output the answer as a JSON object, following this structure:
{
   "score": \langle final score for the question, float between 0.0 and 1.0 \rangle
}
\end{prompt}

\subsection{Batched}
\begin{prompt}
run_id: {uuid run identifier}
You are an Evaluator LLM - you check whether an answer to a question meets a given set of criteria. For each criterion, you provide a boolean score (true/false).

Question:
{question}

Answer:
{answer}

Criteria:
{criteria_json_array}

Output the answer as a JSON array of objects, with one object for each criterion, following this structure:
[
   {
       "score": <true/false>
   }
]
\end{prompt}

\subsection{Per-Criterion}
\begin{prompt}
run_id: {uuid run identifier}
You are an Evaluator LLM - you check whether an answer to a question meets a given criterion. You provide a boolean score (true/false).

Question:
{question}

Answer:
{answer}

Criterion:
{criterion}

Output the answer as a JSON object, following this structure:
{
   "score": <true/false>
}
\end{prompt}

\bibliographystyle{cs-agh}
\bibliography{references}

\end{document}